\documentclass{article} 
\usepackage{iclr2027_conference,times}

\usepackage{amsmath,amsfonts,bm}

\def\eqref#1{equation~\ref{#1}}

\def\1{\bm{1}}

\DeclareMathAlphabet{\mathsfit}{\encodingdefault}{\sfdefault}{m}{sl}
\SetMathAlphabet{\mathsfit}{bold}{\encodingdefault}{\sfdefault}{bx}{n}

\usepackage{hyperref}
\usepackage{url}

\usepackage{booktabs,multirow,colortbl,wrapfig,graphicx}
\definecolor{mycolor}{rgb}{0.886, 0.949, 0.996}

\newcommand{\revise}[1]{\textcolor{black}{#1}}

\title{Cross-Domain Few-Shot Segmentation via Dual-level Distillation on SAM3}

\author{Jiahao Nie$^1$ \ \ \ Yun Xing$^1$ \ \ \ Wenbin An$^2$ \ \ \ Yi Yu$^1$ \ \ \ \ Qixin Zhang$^1$\\
\textbf{Yap-Peng Tan$^{3,1}$ \ \ \ Alex Chi Chung Kot$^4$ \ \ \ Ling Shao$^5$ \ \ \ Shijian Lu$^1$}\thanks{Corresponding author.}\\
$^1$ Nanyang Technological University \ \ \ $^2$ Xi'an Jiaotong University \ \ \ $^3$ VinUniversity\\
$^4$ Shenzhen MSU-BIT University \ \ \ 
$^5$ University of the Chinese Academy of Sciences\\
\texttt{jiahao007@e.ntu.edu.sg} \ \ \ \texttt{shijian.lu@ntu.edu.sg}
}

\newcommand{\gray}[1]{\textcolor{gray}{#1}}

\iclrfinalcopy

\begin{document}

\maketitle

\begin{abstract}
Cross-Domain Few-Shot Segmentation (CD-FSS) aims to segment target objects in unseen domains using only a few annotated references. Recent Segment Anything Model (SAM)-based methods require less task-specific training but rely on pairwise visual matching, whose reliability decreases when reference and target appearances differ, leading to substantial variation in per-target IoU. SAM3 supports promptable concept segmentation and provides a semantic prompt space for learning a reusable category prototype. This prototype produces stable predictions across targets but cannot fully represent the different appearances. Based on these insights, we propose Dual-level Distillation on SAM3 (D$^2$-SAM3), a lightweight framework that uses self-distillation at complementary category and image levels. \textit{(i)} Category Prototype Distillation transfers GT-box-prompted predictions into a reusable category prototype; \textit{(ii)} Visual Residual Distillation calibrates reference-target visual correspondence separately for each category and expresses the resulting visual prediction as a residual relative to the prototype-based prediction; and \textit{(iii)} Reliability-aware Fusion controls this residual based on correspondence reliability and uncertainty of the prototype-based prediction. Together, they produce a category-stable yet target-adaptive representation. With SAM3 frozen, D$^2$-SAM3 optimizes only approximately 8.2K parameters per category. Extensive experiments demonstrate strong CD-FSS performance, robustness to reference selection, and generalization across tasks and semantic granularities.
\end{abstract}
\section{Introduction}

Semantic segmentation has achieved remarkable progress in recent years~\citep{cheng2022masked,kirillov2023segment,wang2024image}, but state-of-the-art performance still typically relies on large-scale pixel-level annotations. This reliance is particularly challenging when segmenting objects in previously unseen domains with scarce annotations, such as medical, satellite, and underwater imagery~\citep{codella2019skin,demir2018deepglobe,islam2020semantic}. Cross-Domain Few-Shot Segmentation (CD-FSS)~\citep{lei2022cross} aims to address this problem by using only a few annotated references to segment target objects in previously unseen domains. Most existing methods first train a few-shot segmentation model on large-scale source-domain data and then adapt it to each target domain~\citep{su2024domain,nie2026cross,fan2024adapting,tong2024lightweight}, incurring heavy training and adaptation costs.

\begin{figure}[t]
    \centering
    \vspace{-8mm}
\includegraphics[width=0.98\linewidth]{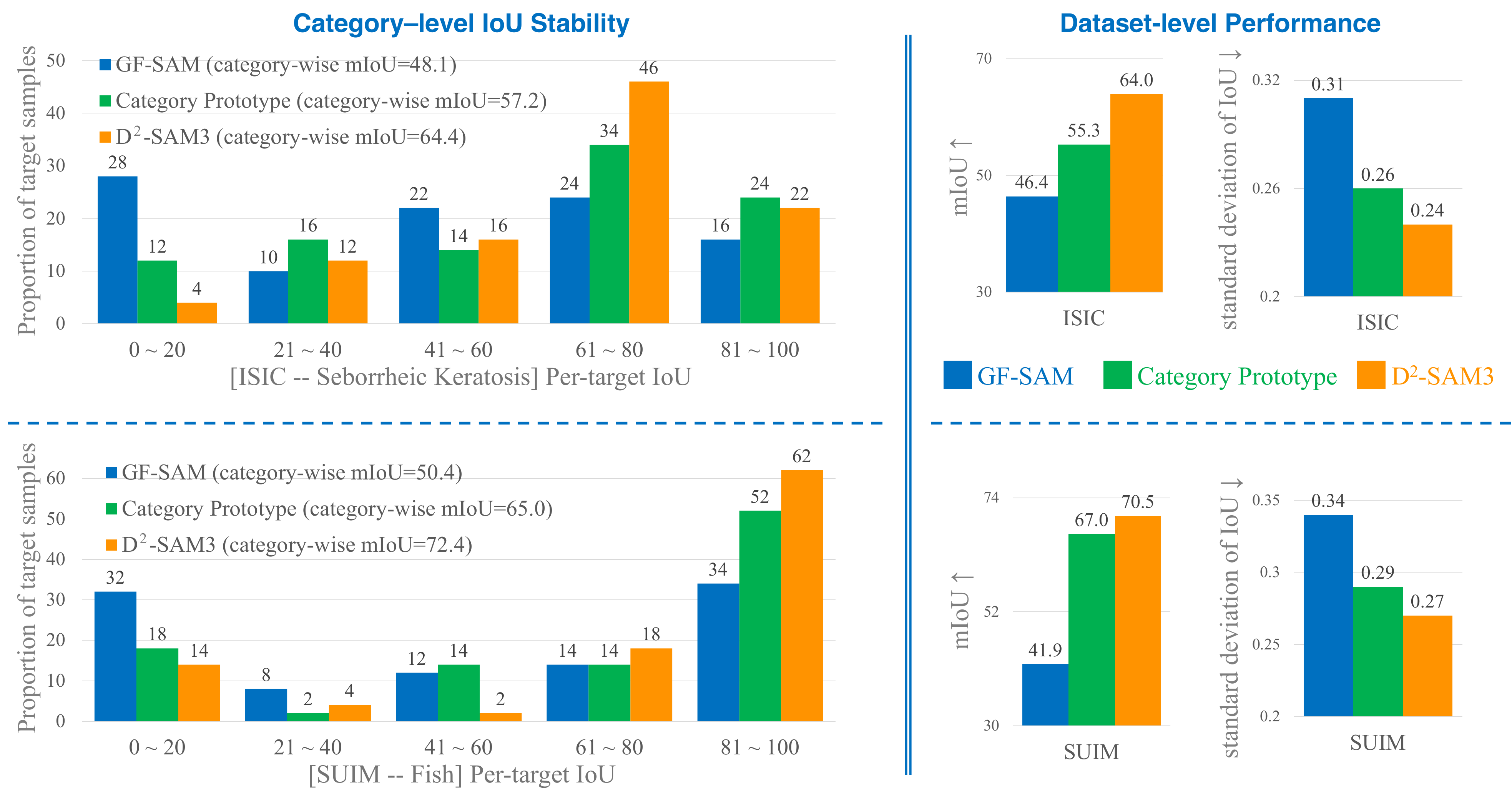}
    \vspace{-3mm}
    \caption{Motivation for Dual-level Distillation on SAM3 (D$^2$-SAM3). \textbf{Left}: For the Seborrheic Keratosis category in ISIC and the Fish category in SUIM, the reference image and target images are fixed for the methods being compared. The per-target IoU distributions are plotted using identical intervals. GF-SAM~\citep{zhang2024bridge} exhibits a widely dispersed IoU distribution, whereas the distilled category prototype yields a more concentrated distribution. \textbf{Right}: Results on the full datasets show that D$^2$-SAM3 achieves higher mIoU ($\uparrow$) and lower standard deviation of per-target IoU ($\downarrow$) than both GF-SAM and the distilled category prototype.}
    \label{fig:motivation}
    \vspace{-4mm}
\end{figure}

The emergence of vision foundation models offers an alternative that requires less task-specific training~\citep{kirillov2023segment,ravi2024sam2}. Pretrained on large-scale and diverse visual data, the Segment Anything Model (SAM) can segment objects from a wide range of categories~\citep{kirillov2023segment}. However, SAM operates primarily as a class-agnostic mask generator conditioned on geometric prompts (\textit{e.g.}, points)~\citep{wei2024semantic,huang2024segment}. Existing SAM-based CD-FSS methods therefore use external visual encoders (\textit{e.g.}, DINOv2~\citep{oquab2023dinov2}) to match features between reference and target images and convert the resulting correspondences into prompt points for segmentation~\citep{liu2023matcher,zhang2024bridge,nie2026boosting}. Because these points are generated separately for each target image, their reliability depends heavily on the visual similarity between the reference and target. Even with a fixed reference, differences in target appearances cause substantial variations in per-target IoU, as illustrated in Fig.~\ref{fig:motivation}~(Left). Sensitivity to different references is further discussed in Sec.~\ref{ssec:stability}. These observations reveal a fundamental limitation of relying exclusively on pairwise visual matching: although it can identify target regions that visually correspond to the reference, it does not provide a stable category prototype that can be reused across target images.

By supporting promptable concept segmentation, SAM3~\citep{carion2025sam3} provides a semantic prompt space in which each target category can be represented by a prototype shared across different target images. The key challenge is how to learn such a prototype from only a few annotated references in a previously unseen domain. The reference mask can be converted into a GT-box prompt, which frozen SAM3 uses to accurately segment the objects in the reference image (refer to Sec.~\ref{ssec:teacher}). This naturally enables self-distillation: inspired by prior work on self-distillation for vision foundation models~\citep{wu2024clipself}, we use the GT-box-prompted prediction as the teacher for learning the category prototype. Once distilled, this prototype produces more stable segmentation results across target images, as indicated by the reduced variation in per-target IoU in Fig.~\ref{fig:motivation}~(Left). However, despite reducing variation in per-target IoU, the category prototype alone yields only a modest mIoU gain over pairwise  visual matching, as shown in Fig.~\ref{fig:motivation}~(Right). This observation indicates that a stable category prototype alone cannot fully represent the different appearances across target images. As analyzed in Sec.~\ref{ssec:visual_similarity}, pairwise visual correspondence provides complementary information when the reference and target are visually similar, but becomes unreliable when their appearances differ. Moreover, prior work shows that the distributions of visual features differ across categories~\citep{nie2026boosting}. Since visual correspondence is computed from these features, its distribution may also vary across categories. We therefore calibrate the visual correspondence separately for each category. The key is therefore to use the prototype-based prediction as the primary and refine it with a visual residual derived from reference-target correspondence.

Based on these insights, we propose Dual-level Distillation on SAM3 (D$^2$-SAM3), which performs self-distillation at two complementary levels using annotated references. At the category level, Category Prototype Distillation (CPD) transfers the GT-box-prompted prediction into a reusable category prototype, which SAM3 uses to produce the primary prediction for each target image. At the image level, Visual Residual Distillation (VRD) learns category-specific calibration of visual correspondence through self-distillation on the annotated reference. During target inference, VRD applies this calibration to the reference-target correspondence and expresses the visual prediction as a residual relative to the prototype-based prediction. Finally, Reliability-aware Fusion (RAF) controls the residual contribution based on the reliability of the reference-target correspondence and the uncertainty of the prototype-based prediction. Together, these components produce a category-stable yet target-adaptive representation. As shown in Fig.\ref{fig:motivation}~(Right), D$^2$-SAM3 achieves higher mIoU and a lower standard deviation of per-target IoU than both pairwise visual matching and the distilled category prototype. SAM3 remains frozen and only approximately 8.2K parameters per category are optimized during adaptation. Extensive experiments show that D$^2$-SAM3 outperforms existing CD-FSS methods, is robust to reference selection, and generalizes to related segmentation tasks and different semantic granularities.

Our contributions are summarized as follows. \textbf{\textit{First}}, we identify a trade-off in CD-FSS: pairwise visual correspondence is reliable when the reference and target are visually similar but becomes unreliable when their appearances differ, whereas a category prototype produces stable predictions but cannot fully represent the different appearances. \textbf{\textit{Second}}, we propose D$^2$-SAM3, a lightweight framework that uses self-distillation at the category and image levels to learn a reusable category prototype and category-specific calibration of visual correspondence from annotated references. This produces a category-stable yet target-adaptive representation while optimizing only approximately 8.2K parameters per category. \textbf{\textit{Third}}, experiments on CD-FSS benchmarks demonstrate strong segmentation performance and robustness to reference selection, while results on related benchmarks show generalization across tasks and semantic granularities.
\section{Related Work}\label{sec:related_work} 

\textbf{Cross-Domain Few-Shot Segmentation.}
Cross-Domain Few-Shot Segmentation (CD-FSS) aims to segment target objects with a few annotated references under significant domain shifts~\citep{lu2021simpler,wang2022remember,tong2025self,wu2024task,chen2024pixel,zhu2025cross,tian2025high,nie2026cross,cong2026divide,nie2026visual}. Early methods~\citep{lei2022cross,fu2024cross} usually follow a two-stage paradigm, first training on large-scale source-domain data and then adapting to each target domain through dynamic refinement~\citep{fan2023darnet}, knowledge transfer~\citep{huang2023restnet}, frequency disentanglement~\citep{tong2024lightweight}, or lightweight adaptation~\citep{fan2024adapting,su2024domain}. With the advent of vision foundation models~\citep{kirillov2023segment,oquab2023dinov2,rombach2022high,ravi2024sam2}, recent studies~\citep{liu2023matcher,zhang2024bridge,zhu2024unleashing,sun2024vrp,liu2024simple,cuttano2025sansa,peng2025sam,xu2025unlocking,ma2026selective} typically establish reference-target visual correspondences and convert them into geometric prompts for SAM.  While pairwise visual correspondence helps localize the target object in each image, it does not provide a stable category prototype, and its reliability varies across reference-target pairs. SAM3~\citep{carion2025sam3} introduces promptable concept segmentation, allowing target categories to be represented in its semantic prompt space. We leverage this capability to distill annotated references into a reusable category prototype. To adapt the category-level prediction to different target images, we use reference-target visual correspondence to provide a residual correction.

\textbf{SAM Adaptation for Downstream Tasks.}
Despite their strong promptable segmentation ability, SAM and its variants~\citep{kirillov2023segment,ravi2024sam2} often require adaptation to specialized domains, including medical~\citep{chen2023samadapter,ma2024medsam,wu2025medicalsamadapter} and satellite   imagery~\citep{li2025segearthov,ding2024samcd,liu2025pointsam}. Existing approaches adapt SAM using large-scale domain-specific annotations~\citep{ma2024medsam}, lightweight trainable modules~\citep{chen2023samadapter,ke2023samhq}, or few-shot target-domain tuning~\citep{xiao2024cat,xiao2024segment}. These methods generally modify the visual encoder or mask decoder for downstream domains. In contrast, we keep SAM3~\citep{carion2025sam3} frozen and use distillation to learn a small set of category-specific parameters from annotated references.

\textbf{Self-Distillation in Vision.}
Self-distillation has been studied in visual self-supervised learning~\citep{zhang2019beyourownteacher,caron2021dino,oquab2023dinov2}.  Unlike conventional distillation~\citep{hinton2015distilling}, where the teacher and student are separate models, self-distillation uses a single model for both roles~\citep{zhang2019beyourownteacher}. Teacher and student may correspond to different training steps~\citep{tarvainen2017meanteacher,grill2020byol}, augmentations~\citep{grill2020byol}, or cropped views~\citep{caron2021dino}. This paradigm has proven effective in large-scale label-free pretraining~\citep{caron2021dino,oquab2023dinov2,simeoni2025dinov3}. Recent studies further apply patch-level self-distillation to pretrained vision-language models for open-vocabulary segmentation~\citep{dong2023maskclip,wu2024clipself,jing2024fineclip}. In FSS, DistillFSS~\citep{de2025distillfss} distills reference knowledge into a student model. Leveraging SAM3's geometric prompts~\citep{carion2025sam3}, we distill predictions from annotated references directly into category prototypes.

\section{Preliminary Study and Motivation}

\subsection{Problem Formulation}

Cross-Domain Few-Shot Segmentation (CD-FSS) aims to segment objects in a target image under domain shifts, conditioned on a few annotated reference images. For each task, a reference set $\mathcal{R}=\{(I_i^r,M_i^r)\}_{i=1}^{K}$ is provided, where $I_i^r$ and $M_i^r$ denote the $i$-th reference image and its corresponding mask, respectively. Given a target image $I^t$ containing objects of the same category, the goal is to predict its segmentation mask $\hat{M}^t$. Our method follows a two-stage process consisting of reference adaptation and target inference~\citep{herzog2024adapt,nie2026cross}. During adaptation, we use $\mathcal{R}$ to distill task-specific representations for the target category. During inference, the learned representations and the reference set are jointly used to segment the target image.

\subsection{Segment Anything Model 3}

\begin{wraptable}{r}{0.46\textwidth}

\vspace{-7.5mm}

\caption{GT-box-prompted SAM3 performance in mIoU (\%).} \label{tab:teacher}


\setlength{\tabcolsep}{3pt}
\renewcommand\arraystretch{1.05}
\centering
\small

\begin{tabular}{l||cccc}

\toprule[1pt]
Method & ISIC & Chest. & DeepG. & SUIM \\ \hline \hline

GF-SAM & 48.7 & 47.6 & 49.5 & 41.9 \\
CPS & 51.3 & 70.0 & 46.0 & 42.8 \\
INSID3 & 54.4 & 78.8 & -- & 54.9 \\

\textbf{SAM3+GT box} & \textbf{72.6} & \textbf{91.0} & \textbf{79.5} & \textbf{86.6} \\ \bottomrule[1pt]
\end{tabular}

\vspace{-4mm}

\end{wraptable}

SAM3~\citep{carion2025sam3} extends the SAM family~\citep{kirillov2023segment,ravi2024sam2} to promptable concept segmentation (PCS), where textual descriptions, image exemplars, or their combination prompt SAM3 to segment all instances of the specified concept. SAM3 also retains geometric prompts, such as bounding boxes, for localized instance segmentation. For PCS, it encodes the prompt and input image into prompt and visual tokens, respectively. Its DETR-style mask decoder~\citep{carion2020end} allows object queries to interact with prompt tokens and produces candidate masks with corresponding scores. These two prompt types play different roles in reference adaptation: we use the concept prompt space to learn a reusable category prototype and prompt the same frozen SAM3 model with a box derived from the annotated reference mask to obtain a GT-box-prompted prediction for self-distillation. We discuss the potential of using manually specified text as a prompt in Appendix.

\subsection{Teacher Predictions from GT-Box Prompts}\label{ssec:teacher}

\begin{wrapfigure}{r}{0.36\textwidth}
  \vspace{-4.5mm}

  \centering
  \includegraphics[width=0.98\linewidth]{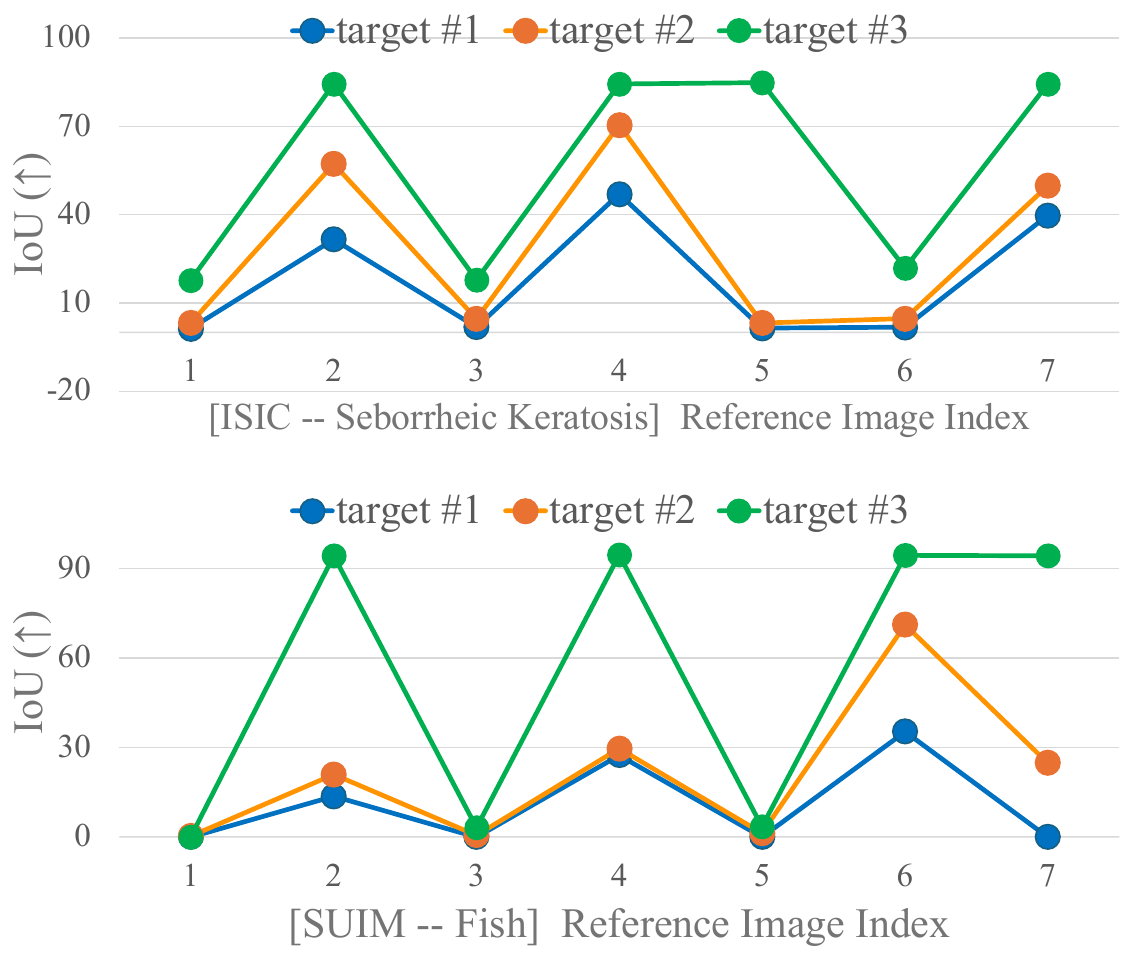}

  \vspace{-2.5mm}

  \caption{Reference sensitivity of GF-SAM under fixed target images.}
  \label{fig:stability}

  \vspace{-3mm}
\end{wrapfigure}

The reference mask provides pixel-level annotation and can be converted into a GT-box prompt, which frozen SAM3 uses to segment the annotated object. Following prior work on knowledge distillation and self-distillation~\citep{hinton2015distilling,zhang2019beyourownteacher}, we use the resulting GT-box-prompted prediction as a teacher supervision. To assess whether this prediction provides reliable supervision, we evaluate frozen SAM3 using GT-box prompts. As shown in Tab.~\ref{tab:teacher}, it achieves 72.6\%, 91.0\%, 79.5\%, and 86.6\% mIoU on the four datasets. These scores substantially exceed those of GF-SAM~\citep{zhang2024bridge}, CPS~\citep{nie2026boosting}, and INSID3~\citep{cuttano2026insid3}, confirming that GT-box-prompted predictions provide reliable teacher supervision for subsequent distillation.

\subsection{Sensitivity to Reference Selection with Fixed Target Images} \label{ssec:stability}

Fig.~\ref{fig:motivation}~(Left) fixes the reference image and varies the target images. Here, we reverse the setting by fixing each target image and varying the annotated references. We evaluate three target images of different difficulty levels from the Seborrheic Keratosis category in ISIC and the Fish category in SUIM, as shown in Fig.~\ref{fig:stability}. The IoUs differ substantially across the selected targets, indicating different levels of segmentation difficulty. Nevertheless, for every fixed target image, the IoU of GF-SAM~\citep{zhang2024bridge} varies considerably across reference selections. Because each target image remains unchanged, this variation cannot be attributed to target difficulty. The variation therefore results from reference selection, confirming the sensitivity of pairwise visual matching and motivating a stable category prototype.

\begin{wraptable}{r}{0.52\textwidth}

\vspace{-7.5mm}

\caption{Comparison between category prototypes and visual matching across reference-target similarity levels within each category.}
\label{tab:visual_similarity}


\renewcommand\arraystretch{1.05}
\centering

\small
\setlength{\tabcolsep}{2.5pt}

\begin{tabular}{l||cc|cc}
\toprule
\multirow{2}*{Dataset / Category} & \multicolumn{2}{c|}{Low Similarity}
& \multicolumn{2}{c}{High Similarity} \\ \cline{2-3}\cline{4-5}

& prototype & visual
& prototype & visual \\ \hline
ISIC / Nevus    & \textbf{66.2} & 61.5 & 73.9 & \textbf{78.4} \\
ISIC / Melanoma & \textbf{56.6} & 50.3 & 64.9 & \textbf{70.4} \\
SUIM / Human       & \textbf{77.6} & 68.6 & 71.4 & \textbf{77.1} \\
SUIM / Reef       & \textbf{56.9} & 38.1 & 67.2 & \textbf{69.1} \\
\bottomrule
\end{tabular}

\vspace{-2mm}

\end{wraptable}

\subsection{Effect of Reference-Target Similarity}
\label{ssec:visual_similarity}

Although the distilled category prototype reduces variation in IoU across target images, its improvement in mIoU over pairwise visual matching remains modest, as shown in Fig.~\ref{fig:motivation}~(Right). To investigate why, we divide reference-target pairs into groups with low and high visual similarity using a DINOv2 correspondence score computed without target masks. The grouping protocol is provided in Appendix. For a fair comparison, we replace the original SAM backbone~\citep{kirillov2023segment} in GF-SAM~\citep{zhang2024bridge} with the same SAM3 backbone~\citep{carion2025sam3} used to produce the category prototype predictions. The category prototype does not access the reference during inference, but the two groups may contain target images with different difficulty. We therefore compare the two methods within each group. As shown in Tab.~\ref{tab:visual_similarity}, the category prototype consistently outperforms visual matching on low-similarity pairs, whereas GF-SAM with SAM3 performs better on high-similarity pairs.  This crossover explains the limited improvement in overall mIoU and shows that the two predictions are complementary across similarity levels: the category prototype performs better on pairs with low visual similarity, whereas visual matching performs better on pairs with high visual similarity.

\section{Method}

\begin{figure}[t]
    \centering
    \vspace{-10mm}
    \includegraphics[width=0.96\linewidth]{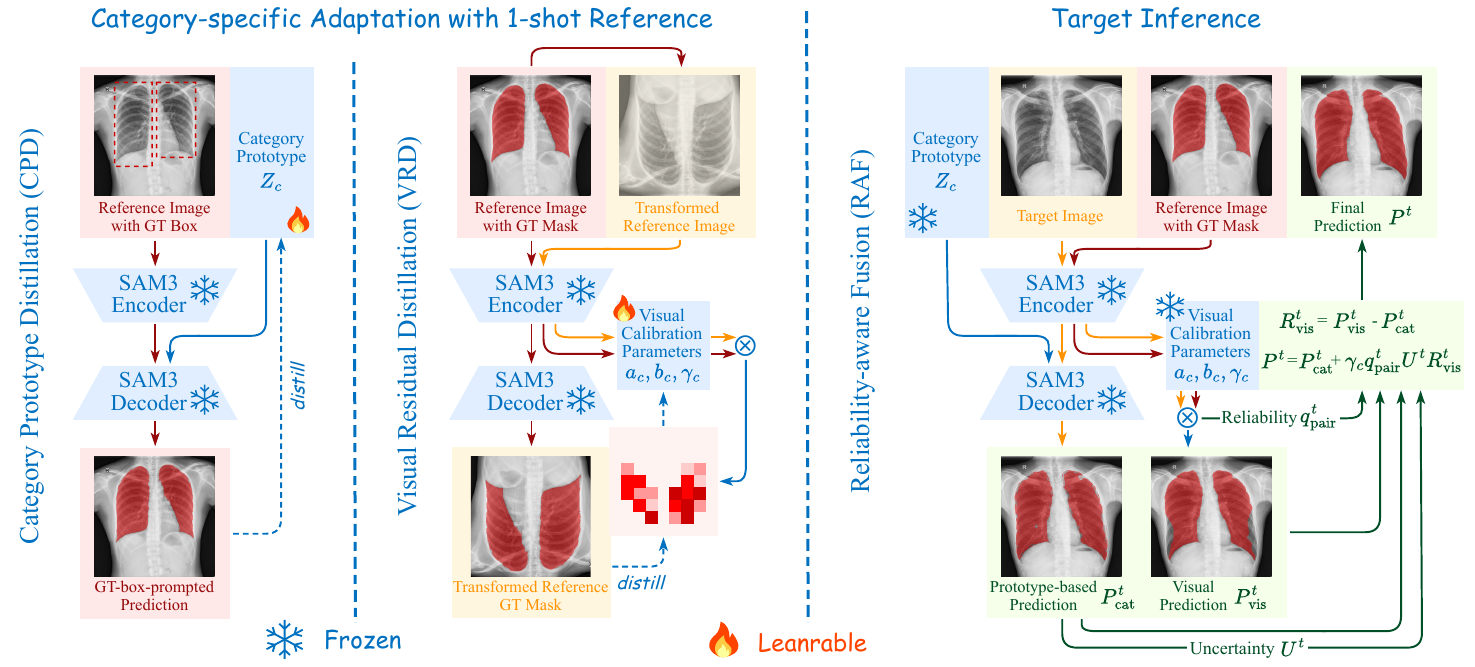}
    \vspace{-3mm}
    \caption{Overview of our proposed D$^2$-SAM3. \textbf{Left}: Category  Prototype Distillation (CPD) transfers GT-box-prompted SAM3 predictions into a reusable category prototype. \textbf{Middle}: Visual Residual Distillation (VRD) learns category-specific calibration for reference-target visual correspondence. \textbf{Right}: Reliability-aware Fusion (RAF) adaptively incorporates this residual according to pairwise reliability and semantic uncertainty.}
    \label{fig:model}
    \vspace{-2mm}
\end{figure}

Our Dual-level Distillation on SAM3 (D$^2$-SAM3) constructs a representation that is category-stable yet target-adaptive. As illustrated in Fig.~\ref{fig:model}, it consists of reference adaptation and target inference, with SAM3 kept frozen. During reference adaptation, Category Prototype Distillation learns a reusable category prototype, while Visual Residual Distillation learns category-specific calibration of visual correspondence. During target inference, the category prototype produces the primary prediction, which is refined by a visual residual derived from calibrated reference-target correspondence. Reliability-aware Fusion controls the contribution of this residual based on the reliability of the correspondence and the uncertainty of the prototype-based prediction.

\subsection{Category Prototype Distillation}

Given an annotated reference $(I^r,M^r)$ of category $c$, Category Prototype Distillation (CPD) learns a reusable category prototype from the GT-box-prompted prediction of frozen SAM3. We derive a bounding box $B^r=\operatorname{Box}(M^r)$ and obtain the GT-box-prompted teacher prediction:
\begin{equation}
    P_T^r = \mathcal{S}_{\mathrm{box}}(I^r,B^r),
\end{equation}
where $\mathcal{S}_{\mathrm{box}}$ denotes frozen SAM3 inference with a box prompt. Since the box localizes the annotated object, $P_T^r$ provides reliable teacher supervision for learning the category prototype (refer to Sec.~\ref{ssec:teacher}). We represent category $c$ using learnable prompt embeddings $\widetilde{Z}_c\in\mathbb{R}^{L\times d}$ initialized from its textual embedding. Let $\mathcal{S}_{\mathrm{sem}}$ denote SAM3 inference with a category prototype and without geometric prompts. Starting from $\widetilde{Z}_c$, we first obtain a preliminary prototype $\bar{Z}_c$ using binary cross-entropy and Dice supervision from $M^r$, with prediction $\bar{P}_S^r=\mathcal{S}_{\mathrm{sem}}(I^r,\bar{Z}_c)$. We then refine it into $Z_c$, whose prediction is $P_S^r=\mathcal{S}_{\mathrm{sem}}(I^r,Z_c)$.

Let $\Omega_d$ contain pixels correctly predicted by $P_T^r$ but incorrectly by $\bar{P}_S^r$, and let $\Omega_p$ contain pixels correctly predicted by $\bar{P}_S^r$, with correctness evaluated against $M^r$. The refinement objective is:
\begin{equation}
    \mathcal{L}_{\mathrm{CPD}} = \lambda_d\mathcal{L}_{\mathrm{dist}}(P_S^r,P_T^r;\Omega_d) + \lambda_p\mathcal{L}_{\mathrm{pres}}(P_S^r,\bar{P}_S^r;\Omega_p) + \lambda_r\lVert Z_c-\bar{Z}_c\rVert_2^2.
\end{equation}
Here, $\mathcal{L}_{\mathrm{dist}}$ distills the teacher prediction on pixels misclassified by the preliminary prototype, while $\mathcal{L}_{\mathrm{pres}}$ preserves the preliminary prototype's correct predictions. After reference adaptation, the final prototype $Z_c$ is reused across target images to produce the prototype-based prediction:
\begin{equation}
    P_{\mathrm{cat}}^t = \mathcal{S}_{\mathrm{sem}}(I^t,Z_c),
\end{equation}
where $P_{\mathrm{cat}}^t$ is the primary prediction for the target image.

\subsection{Visual Residual Distillation}

Although the category prototype produces stable predictions across target images, it does not use the visual correspondence between the annotated reference and the current target and therefore cannot use their visual similarity to refine the target prediction (refer to Sec.~\ref{ssec:visual_similarity}). We therefore retain the annotated reference and extract $F^r=\mathcal{E}(I^r)$ using the frozen SAM3 image encoder. Let $M^r$ denote the reference mask resized to the feature resolution. Using $M^r$, we average the reference features over the foreground and background regions:
\begin{equation}
    v_c^{\mathrm{fg}} = \operatorname{Norm}\left(\frac{\sum_xM^r(x)F^r(x)}{\sum_xM^r(x)}\right), \quad v_c^{\mathrm{bg}} = \operatorname{Norm}\left(\frac{\sum_x(1-M^r(x))F^r(x)}{\sum_x(1-M^r(x))}\right),
\end{equation}
where $\operatorname{Norm}(\cdot)$ denotes $L_2$ normalization. Given target features $F^t=\mathcal{E}(I^t)$, their foreground-background correspondence margin is:
\begin{equation}
    A^t(x) = \operatorname{sim}\bigl(F^t(x),v_c^{\mathrm{fg}}\bigr) - \operatorname{sim}\bigl(F^t(x),v_c^{\mathrm{bg}}\bigr),
\end{equation}
where $\operatorname{sim}(\cdot,\cdot)$ denotes cosine similarity. We rank the target locations using $A^t$ according to the foreground proportion of the reference. The resulting threshold $\tau^t$ centers the correspondence values, while the foreground-background contrast $\kappa^t$ normalizes their scale. The definitions of $\tau^t$ and $\kappa^t$ are provided in Appendix. Because the distribution of visual correspondence may vary across categories, Visual Residual Distillation (VRD) learns a category-specific scale $a_c$ and shift $b_c$ to calibrate the correspondence:
\begin{equation}
    P_{\mathrm{vis}}^t(x) = \sigma\left(a_c\frac{A^t(x)-\tau^t}{T_v\kappa^t} + b_c\right),
\end{equation}
where $T_v$ is a fixed temperature and $\sigma(\cdot)$ is the sigmoid function. The parameters $a_c$ and $b_c$ are learned through self-distillation using appearance-preserving views of the annotated reference and the corresponding GT-box-prompted predictions. This requires no additional annotated images; the complete objective is provided in Appendix. Rather than treating $P_{\mathrm{vis}}^t$ as an independent prediction, we express it as a residual relative to the prototype-based prediction:
\begin{equation}
R_{\mathrm{vis}}^t=P_{\mathrm{vis}}^t-P_{\mathrm{cat}}^t.
\end{equation}
Here, $R_{\mathrm{vis}}^t$ is the difference between the visual and prototype-based predictions for the current reference-target pair. The term ``residual'' refers to this difference in prediction space rather than a feature-level residual connection.

\subsection{Reliability-aware Fusion} \label{ssec:raf}

Even after category-specific calibration, the reliability of the visual residual still depends on the reference-target correspondence. Reliability-aware Fusion (RAF) estimates this reliability using correspondence contrast and cycle consistency. Specifically, we pool the target features over the estimated foreground and background regions and match the pooled features back to the reference features to reconstruct the reference mask. Comparing this reconstruction with the known reference annotation produces a chance-normalized cycle reliability $q_{\mathrm{cyc}}^t$. We additionally compare the target contrast $\kappa^t$ with the reference self-contrast $\kappa^r$:
\begin{equation}
    q_{\mathrm{ctr}}^t = \operatorname{clip}\left(\frac{\kappa^t}{\kappa^r},0,1\right), \qquad
    q_{\mathrm{pair}}^t = q_{\mathrm{ctr}}^t\bigl(q_{\mathrm{cyc}}^t\bigr)^{\eta},
\end{equation}
where $\operatorname{clip}(z,l,u)$ restricts $z$ to $[l,u]$, and $\eta$ controls the effect of cycle reliability. The detailed cycle construction is provided in Appendix.

RAF weights the visual residual according to the uncertainty of the prototype-based prediction:
\begin{equation}
    U^t(x) = \left[4P_{\mathrm{cat}}^t(x)\bigl(1-P_{\mathrm{cat}}^t(x)\bigr)\right]^\beta, \label{eq:prediction_uncertainty}
\end{equation}
where $\beta$ controls how strongly the weight is concentrated in uncertain regions. Let $\gamma_c$ denote the category-specific residual weight learned during reference adaptation. The final prediction is:
\begin{equation}
    P^t(x) = \operatorname{clip}\left(P_{\mathrm{cat}}^t(x) + \gamma_c q_{\mathrm{pair}}^tU^t(x)R_{\mathrm{vis}}^t(x),0,1\right).
    \label{eq:final_prediction}
\end{equation}
Thus, the prototype-based prediction remains primary, while the visual residual contributes when the reference-target correspondence is reliable and the prototype-based prediction is uncertain.
\section{Experiments}

\subsection{Dataset}

We evaluate D$^2$-SAM3 on four Cross-Domain Few-Shot Segmentation (CD-FSS) datasets covering medical imaging, remote sensing, and underwater imagery. \textbf{ISIC2018}~\citep{codella2019skin,tschandl2018ham10000} contains images for skin lesion analysis across three lesion categories. \textbf{Chest X-Ray}~\citep{candemir2013lung,jaeger2013automatic} comprises X-ray images collected for tuberculosis screening. \textbf{DeepGlobe}~\citep{demir2018deepglobe} contains satellite images from six terrain categories: urban, agriculture, rangeland, forest, water, and barren. Following PATNet~\citep{lei2022cross}, we divide the original images into small patches for evaluation. \textbf{SUIM}~\citep{islam2020semantic} is an underwater image dataset with six object categories: fish, plants, divers, robots, ruins, and rocks.

\begin{table}[t]

\vspace{-7mm}

\caption{Quantitative comparison between the proposed D$^2$-SAM3 and existing methods on four CD-FSS benchmarks in mIoU (\%). Results are taken from the original papers whenever available. Methods marked by \(^{*}\) require reference adaptation and are averaged over ten random reference selections. The best result within each method group is highlighted in \textbf{bold}.}
\label{tab:cdfss}

\renewcommand\arraystretch{1.0}
\centering

\small
\setlength{\tabcolsep}{8pt}

\begin{tabular}{l||cc|cc|cc|cc}

\toprule[1pt]
\multirow{2}*{Method} & \multicolumn{2}{c|}{ISIC} & \multicolumn{2}{c|}{Chest X-Ray} & \multicolumn{2}{c|}{DeepGlobe} & \multicolumn{2}{c}{SUIM}\\ \cline{2-9}

& 1-shot & 5-shot & 1-shot & 5-shot & 1-shot & 5-shot & 1-shot & 5-shot\\ \hline\hline
\multicolumn{9}{c}{\textit{\textbf{Conventional ResNet-/ViT-based Methods}}}\\ \hline

ISA~\textsubscript{\gray{ICCV'25}} & 37.2 & 56.1 & 83.4 & 86.3 & 44.3 & 52.7 & \textbf{44.1} & --\\
DR-Adapter~\textsubscript{\gray{CVPR'24}} & 40.8 & 48.9 & 82.4 & 82.3 & 41.3 & 50.1 & -- & --\\
PATNet~\textsubscript{\gray{ECCV'22}} & 41.2 & 53.6 & 66.6 & 70.2 & 37.9 & 43.0 & 32.1 & 40.2\\
ABCDFSS~\textsubscript{\gray{CVPR'24}} & 45.7 & 53.3 & 79.8 & 81.4 & 42.6 & 49.0 & 35.1 & \textbf{41.3}\\
SDRC~\textsubscript{\gray{ICML'25}} & 46.6 & 55.0 & 82.9 & 84.8 & 43.2 & 46.8 & -- & --\\
DFN~\textsubscript{\gray{ICML'25}} & 50.4 & 58.5 & 83.2 & \textbf{87.1} & 39.5 & 47.7 & -- & --\\
LoEC~\textsubscript{\gray{CVPR'25}} & 52.9 & 62.4 & \textbf{83.9} & 84.1 & 42.1 & 51.5 & -- & --\\
IFA~\textsubscript{\gray{CVPR'24}} & 66.3 & 69.8 & 74.0 & 74.6 & 50.6 & 58.8 & -- & --\\
DATO~\textsubscript{\gray{CVPR'25}} & \textbf{68.8} & \textbf{70.3} & 79.6 & 81.1 & \textbf{51.1} & \textbf{59.3} & -- & --\\
\hline\hline

\multicolumn{9}{c}{\textit{\textbf{Vision Foundation Model-based Methods}}}\\ \hline
PerSAM~\textsubscript{\gray{ICLR'24}} & 23.9 & -- & -- & -- & 31.4 & -- & -- & --\\
Matcher~\textsubscript{\gray{ICLR'24}} & 38.6 & 35.0 & 66.8 & 66.3 & 48.1 & 50.9 & 37.9 & 41.4\\
APSeg~\textsubscript{\gray{CVPR'24}} & 45.4 & 54.0 & 84.1 & 84.5 & 35.9 & 40.0 & -- & --\\
TAVP~\textsubscript{\gray{arXiv'24}} & 54.9 & -- & -- & -- & 46.1 & -- & -- & --\\
CPS~\textsubscript{\gray{arXiv'26}} &51.3 & 56.6 & 70.0 & 70.2 & 46.0 & 49.8 & 42.8 & 48.8\\
GF-SAM~\textsubscript{\gray{NeurIPS'24}} & 48.7 & 55.2 & 47.6 & 47.4 & 49.5 & \textbf{57.7} & 41.9 & 42.9\\
PerSAM-F$^*$~\textsubscript{\gray{ICLR'24}} & 20.5 & -- & 38.7 & -- & 46.5 & -- & 10.3 & --\\
VLP-SAM$^*$~\textsubscript{\gray{arXiv'25}} & 34.8 & 45.9 & 54.7 & 59.1 & 48.1 & 52.4 & 16.9 & 26.9\\
INSID3~\textsubscript{\gray{CVPR'26}} & 54.4 & 63.9 & 78.8 & 80.1 & -- & -- & 54.9 & 61.7\\
\cellcolor{mycolor}\textbf{D$^2$-SAM3}$^*$ & \cellcolor{mycolor}\textbf{63.0} & \cellcolor{mycolor}\textbf{64.5} & \cellcolor{mycolor}\textbf{89.1} & \cellcolor{mycolor}\textbf{89.6} & \cellcolor{mycolor}\textbf{56.5} & \cellcolor{mycolor}57.1 & \cellcolor{mycolor}\textbf{71.0} & \cellcolor{mycolor}\textbf{72.6}\\

\bottomrule[1pt]
\end{tabular}

\vspace{-3mm}

\end{table}

\subsection{\revise{Implementation Details}}

\revise{We use the pretrained SAM3~\citep{carion2025sam3} and keep its parameters frozen. All images are processed at $1008\times1008$ resolution. In the $K$-shot setting, we randomly select $K$ annotated references per category to learn the category prototype and visual calibration parameters, which are then reused across target images without further gradient updates. During inference, we follow the dataset splits and reference-target sampling protocols of the existing methods~\citep{liu2023matcher,zhang2024bridge}, using the same reference-target pairs with disjoint reference and target sets. We also follow the same metric aggregation procedure: intersections and unions are accumulated across target images within each category to compute category-level IoU, and mIoU is obtained by averaging across categories. Results averaged over multiple random reference selections are explicitly indicated.}

\subsection{Comparison with State-of-the-Art Methods}

\textbf{Comparison with Conventional Methods.} As shown in Tab.~\ref{tab:cdfss}, our proposed D$^2$-SAM3 outperforms conventional ResNet- and ViT-based approaches in most settings, with particularly strong results on Chest X-Ray and SUIM~\footnote{Unless otherwise specified, all comparisons use a single randomly selected reference shared across methods, without averaging over multiple reference selections. Consequently, D$^2$-SAM3 results reported in other tables may differ slightly from those in Tab.~\ref{tab:cdfss}, which are averaged over multiple reference selections.}. It also remains competitive on ISIC and DeepGlobe, showing strong performance across target domains while keeping SAM3 frozen.

\begin{wrapfigure}{r}{0.44\textwidth}
    \centering
    \vspace{-2mm}
    \includegraphics[width=0.98\linewidth]{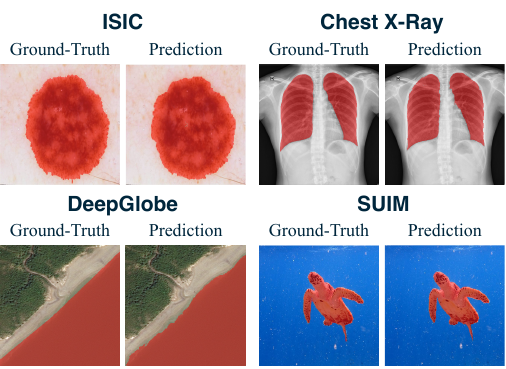}
    \vspace{-2mm}
    \caption{Qualitative results (red mask) of D$^2$-SAM3 on samples from four datasets. More samples are in Appendix.}
    \vspace{-4mm}
    \label{fig:vis}
\end{wrapfigure}

\textbf{Comparison with Vision Foundation Model-based Methods.} Our D$^2$-SAM3 achieves the best performance in seven of the eight settings. Compared with the strongest competing results, it improves ISIC by 8.1\% and 0.6\%, Chest X-Ray by 5.0\% and 5.1\%, and SUIM by 16.1\% and 10.9\% under the 1-shot and 5-shot settings, respectively. It also improves the 1-shot DeepGlobe result by 7.0\%, while achieving a competitive 57.1\% mIoU in the 5-shot setting. Overall, D$^2$-SAM3 outperforms methods based on vision foundation models in seven of the eight settings while keeping SAM3 frozen. Fig.~\ref{fig:vis} presents qualitative predictions of D$^2$-SAM3 on the four CD-FSS datasets. The backbone-controlled comparisons in Appendix further show that these improvements arise from our designs rather than the SAM3 backbone alone.

\textbf{Reference Efficiency.} Our D$^2$-SAM3 exhibits strong annotation efficiency in the few-shot setting. Under the 1-shot setting, it achieves 63.0\%, 89.1\%, 56.5\%, and 71.0\% mIoU on ISIC, Chest X-Ray, DeepGlobe, and SUIM. Increasing the number of references to five brings further gains of \revise{1.5\%, 0.5\%, 0.6\%, and 1.6\%}, respectively. On average, the 1-shot result reaches 98.5\% of the corresponding 5-shot mIoU. These results show that a single annotated reference is sufficient for D$^2$-SAM3 to approach its 5-shot performance. \revise{The strong 1-shot results are consistent with our design that our learned reusable category prototype and reliability-controlled visual corrections reduce reliance on visually similar references and obtain robust and accurate segmentations.} The extension to the 5-shot setting is described in Appendix.

\subsection{Ablation Study}

Tab.~\ref{tab:ablation} evaluates the three key designs of our D$^2$-SAM3. CPD alone substantially outperforms VRD alone across all four datasets, supporting our use of the prototype-based prediction as the primary prediction. Combining CPD with VRD using static fusion improves ISIC, Chest X-Ray, DeepGlobe, and SUIM by 5.4\%, 1.1\%, 7.9\%, and 2.4\%, respectively.
\begin{wraptable}{r}{0.54\textwidth}

\vspace{-4mm}

\caption{Ablation studies of Category Prototype Distillation (CPD), Visual Residual Distillation (VRD), and Reliability-aware
Fusion (RAF) under the 1-shot setting in mIoU (\%). All use the same frozen SAM3.}
\label{tab:ablation}


\renewcommand\arraystretch{1.0}
\centering
\small
\setlength{\tabcolsep}{4pt}

\begin{tabular}{l||cccc}
\toprule[1pt]
Incorporated design & ISIC & Chest. & DeepG. & SUIM \\ \hline\hline
VRD alone & 32.0 & 68.8 & 33.1 & 29.4 \\
CPD alone & 55.3 & 86.8 & 47.4 & 67.0 \\
CPD $+$ VRD & 60.7 & 87.9 & 55.3 & 69.4 \\
\cellcolor{mycolor}\textbf{CPD $+$ VRD $+$ RAF} & \cellcolor{mycolor}\textbf{64.0} & \cellcolor{mycolor}\textbf{88.9} & \cellcolor{mycolor}\textbf{57.6} & \cellcolor{mycolor}\textbf{70.5} \\
\bottomrule[1pt]
\end{tabular}

\vspace{-2mm}

\end{wraptable}
This shows that reference-target visual correspondence improves the prototype-based prediction. Adding RAF, which controls the residual contribution based on correspondence reliability and prediction uncertainty, further improves static fusion by 3.3\%, 1.0\%, 2.3\%, and 1.1\% across the four datasets. These results validate the complementary contributions of the category prototype, visual residual, and adaptive fusion. Detailed ablations of each design are provided in Appendix.

\begin{wraptable}{r}{0.6\textwidth}

\vspace{-8mm}

\caption{Stability comparison over ten random reference selections, reported as mean mIoU (\%) $\pm$ standard deviation.}
\label{tab:stability}


\renewcommand\arraystretch{1.0}

\centering 
\small
\setlength{\tabcolsep}{1pt}

\begin{tabular}{l||cccc}
\toprule[1pt]

Method & ISIC & Chest X-Ray & DeepGlobe & SUIM \\\hline\hline
PerSAM-F~\textsubscript{\gray{ICLR'24}} & $20.5\!\pm\!7.3$ & $38.7\!\pm\!8.6$ & $46.5\!\pm\!11.7$ & $10.3\!\pm\!6.9$ \\
VLP-SAM~\textsubscript{\gray{arXiv'25}} & $34.8\!\pm\!6.0$ & $54.7\!\pm\!13.4$ & $48.1\!\pm\!17.8$ & $16.9\!\pm\!7.2$\\
CAT-SAM~\textsubscript{\gray{ECCV'24}} & $52.3\!\pm\!5.6$ & $75.0\!\pm\!3.6$ & $29.7\!\pm\!20.3$ & $18.6\!\pm\!6.3$\\
CPD alone & $55.3\!\pm\!6.4$ & $88.3\!\pm\!1.2$ & $50.2\!\pm\!3.4$ & $63.2\!\pm\!4.1$ \\
\cellcolor{mycolor}\textbf{D$^2$-SAM3} & \cellcolor{mycolor}$\textbf{63.0}\!\pm\!\textbf{2.5}$ & \cellcolor{mycolor}$\textbf{89.1}\!\pm\!\textbf{0.6}$ & \cellcolor{mycolor}$\textbf{56.5}\!\pm\!\textbf{1.4}$ & \cellcolor{mycolor}$\textbf{71.0}\!\pm\!\textbf{1.4}$\\

\bottomrule[1pt]
\end{tabular}

\vspace{-4mm}

\end{wraptable}

\subsection{Robustness to Reference Image Selection}

Because D$^2$-SAM3 learns category-specific parameters from annotated references, its robustness to reference selection is important. We evaluate ten randomly selected references for each category and compare D$^2$-SAM3 with PerSAM-F~\citep{zhang2023personalize}, VLP-SAM~\citep{sakurai2025vision}, and CAT-SAM~\citep{xiao2024cat}. As shown in Tab.~\ref{tab:stability}, D$^2$-SAM3 achieves the highest mean mIoU and the lowest standard deviation across reference selections on all four datasets. In particular, the standard deviations are only 2.5, 0.6, 1.4, and 1.4 mIoU on ISIC, Chest X-Ray, DeepGlobe, and SUIM, respectively, demonstrating substantially lower sensitivity to the selected references. Compared with CPD alone, the full method further reduces the standard deviation, showing that incorporating the visual residual through RAF improves robustness to reference selection. Hyperparameter sensitivity is discussed in Appendix.

\begin{wraptable}{r}{0.48\textwidth}

\vspace{-15.5mm}

\caption{Efficiency comparison under the 1-shot CD-FSS setting. Preparation refers to the optimization performed before target inference, including source training, target adaptation, or self-distillation, depending on the method.}
\label{tab:efficiency}


\renewcommand\arraystretch{1.0}
\centering

\small

{\setlength{\tabcolsep}{8.5pt}
\begin{tabular}{l||ccc}
\toprule[1pt]
\multicolumn{4}{c}{\textit{\textbf{ResNet-based Methods}}}\\ \hline
\multirow{2}*{Method} & \multicolumn{3}{c}{Runtime (min)}\\ \cline{2-4}
& Preparation & Inference & Total\\ \hline\hline
PATNet & 538 & 5 & 543\\
IFA & 541 & 5 & 546\\\hline\hline

\end{tabular}}

{\setlength{\tabcolsep}{2.8pt}
\begin{tabular}{l||ccc|c|c}

\multicolumn{6}{c}{\textit{\textbf{SAM-based Methods}}}\\ \hline
\multirow{2}*{Method} & \multicolumn{3}{c|}{Runtime (min)} & Model size & FLOPs\\ \cline{2-4}
& Prep. & Inf. & Total & (M) & (T)\\ \hline\hline
Matcher  & -- & 41 & 41 & 945 & \textbf{9}\\
GF-SAM  & -- & 9 & 9 & 945 & \textbf{9}\\
\cellcolor{mycolor}\textbf{D$^2$-SAM3} & \cellcolor{mycolor}2 & \cellcolor{mycolor}\textbf{5} & \cellcolor{mycolor}\textbf{7} & \cellcolor{mycolor}\textbf{840} & \cellcolor{mycolor}11\\

\bottomrule[1pt]
\end{tabular}}
\vspace{-3mm}

\end{wraptable}

\subsection{Efficiency Analysis}

Tab.~\ref{tab:efficiency} compares representative CD-FSS methods using the same hardware and evaluation protocol \revise{on ISIC under the 1-shot setting}. Conventional methods such as PATNet~\citep{lei2022cross} and IFA~\citep{nie2024cross} require more than 500 minutes of source training and target adaptation, resulting in total runtimes exceeding 540 minutes. In contrast, D$^2$-SAM3 completes reference adaptation in \revise{approximately 2 minutes for all three categories, with approximate 35 seconds per category}, by keeping SAM3 frozen and optimizing approximately 8.2K parameters per category (refer to Appendix). It subsequently processes \revise{the full evaluation set of 600 images} in 5 minutes, \revise{measured separately from adaptation}. Compared with Matcher and GF-SAM, D$^2$-SAM3 also requires less inference time and fewer total model parameters (840M), while requiring comparable FLOPs. These results demonstrate efficient reference adaptation and target inference with few trainable parameters.

\subsection{Generalization across Tasks}

Beyond CD-FSS, we evaluate the generalization of D$^2$-SAM3 on three In-Domain Few-Shot Segmentation benchmarks and two One-Shot Part Segmentation benchmarks, with further details provided in Appendix.
As shown in Tab.~\ref{tab:idfss},
D$^2$-SAM3 achieves the best performance on four of the five benchmarks.
Compared with the strongest competing results,
\begin{wraptable}{r}{0.55\textwidth}

\vspace{-3.5mm}

\caption{Generalization under the 1-shot setting in mIoU (\%). The best results are highlighted in \textbf{bold}.}
\label{tab:idfss}


\renewcommand\arraystretch{1.0}
\centering
\small
\setlength{\tabcolsep}{3.7pt}

\begin{tabular}{l||ccc|cc}
\toprule[1pt]
\multirow{2}*{Method} & \multicolumn{3}{c|}{In-Domain FSS} & \multicolumn{2}{c}{Part Segmentation} \\ \cline{2-6}
& Pascal. & COCO. & FSS. & PASCAL. & PACO. \\ \hline\hline
PerSAM & 43.1 & 23.0 & 71.2 & 32.5 & 22.5 \\
PerSAM-F & 48.5 & 23.5 & 75.6 & 32.9 & 22.7 \\
Matcher & 68.1 & 52.7 & 87.0 & 42.9 & 34.7 \\
VRP-SAM & 71.9 & 53.9 & -- & -- & -- \\
GF-SAM & 72.1 & 58.7 & \textbf{88.0} & 44.5 & 36.3 \\
CPS & -- & 49.2 & 81.7 & -- & -- \\
INSID3 & -- & 57.6 & -- & -- & -- \\
\cellcolor{mycolor}\textbf{D$^2$-SAM3} & \cellcolor{mycolor}\textbf{86.4} & \cellcolor{mycolor}\textbf{75.3} & \cellcolor{mycolor}86.8 & \cellcolor{mycolor}\textbf{62.2} & \cellcolor{mycolor}\textbf{45.1} \\

\bottomrule[1pt]
\end{tabular}
\vspace{-6mm}
\end{wraptable}
it improves PASCAL-5i~\citep{shaban2017one} and COCO-20i~\citep{nguyen2019feature} by 14.3\% and 16.6\%, respectively. It also surpasses GF-SAM by 17.7\% on PASCAL-Part~\citep{chen2014detect} and 8.8\% on PACO-Part~\citep{ramanathan2023paco}, while remaining competitive on FSS-1000~\citep{li2020fss}. These results demonstrate strong generalization across object- and part-level segmentation tasks. Qualitative results are provided in Appendix.

\section{Conclusion}

In this work, we revisit pairwise visual matching in CD-FSS and identify a stability-adaptability trade-off between category prototypes and reference-target visual correspondence. We propose D$^2$-SAM3, which combines a reusable category prototype with visual residuals derived from reference-target correspondence. Category Prototype Distillation transfers GT-box-prompted predictions into a stable category prototype, Visual Residual Distillation learns category-specific calibration of visual correspondence, and Reliability-aware Fusion controls the residual contribution based on correspondence reliability and uncertainty of the prototype-based prediction. With SAM3 frozen, D$^2$-SAM3 optimizes only approximately 8.2K parameters per category. Extensive experiments demonstrate strong segmentation performance, robustness to reference selection, and generalization across tasks and semantic granularities.

\bibliography{iclr2027_conference}
\bibliographystyle{iclr2027_conference}

\end{document}